\documentclass[10pt,twocolumn,letterpaper]{article}

\usepackage{cvpr}              
\usepackage{multirow}
\usepackage{float}
\definecolor{cvprblue}{rgb}{0.21,0.49,0.74}
\usepackage[pagebackref,breaklinks,colorlinks,allcolors=cvprblue]{hyperref}

\def\paperID{*****} 
\def\confName{CVPR}
\def\confYear{2026}

\title{Multi-Part Triplane-based Gaussian Splatting for Efficient Articulable Object Modeling}

\author{
Pingping Cai \quad Guan-Ming Su\\
Dolby Laboratories\\
{\tt\small pcai@email.sc.edu \quad guanmingsu@ieee.org}
}

\begin{document}
\maketitle
\begin{abstract}
Articulable object modeling is fundamental for interactive digital twins in VR/AR, robotics, and simulation. While 3D Gaussian Splatting enables high-fidelity novel-view rendering, existing methods are largely designed for static scenes and struggle to provide controllable, part-level articulation with compact model size. This gap is especially critical for real-world objects, where multi-part structures, cross-state occlusion, and mixed joint types make joint learning and geometry reconstruction difficult.
In this work, we present \textbf{Multi-Part Triplane-based Gaussian Splatting (MP-TVGS)}, a unified framework for efficient and controllable articulated-object modeling from multi-state, multi-view images. Our key idea is to leverage a triplane-based representation for efficiency while decoupling the canonical representation from motion. Specifically, we learn anchors and triplane features in a canonical space and apply explicit part-wise forward kinematics to generate articulated states. This design mitigates feature inconsistency during motion and supports stable optimization for both revolute and prismatic joints. To further improve stability and performance, we introduce regularization losses that encourage meaningful joint position and geometric consistency.
The proposed framework jointly optimizes appearance, geometry, and motion parameters in an end-to-end manner, producing compact representations that remain structurally interpretable and articulation-ready. 
\end{abstract}    

\section{Introduction}
\label{sec:intro}
Interactive 3D scene representations are becoming a core component of VR/AR/XR systems, robotics, and digital-twin applications \cite{yu2025wonderworld, han2021reconstructing, hassan2021populating}. Among recent advances in creating 3D scene \cite{xing2023codetalker, dai2025go,cai2024radiative, lyu20243dgsr,laoless,zhong20264d, cai2025baking}, 3D Gaussian Splatting (GS) has shown an excellent quality for 3D scene reconstruction and photorealistic novel-view synthesis from multi-view images \cite{kerbl20233d, kathariya2025gaussian}. However, most existing 3D-GS methods are designed for static scenes and do not directly support {articulable} objects.

Real-world objects are inherently structured and dynamic, containing multiple rigid parts connected by different joint types. For practical interaction, a representation must not only render high-quality appearance, but also produce physically plausible part-level motion under user control, which introduces a fundamental gap between static neural rendering and articulable digital-twin modeling \cite{weng2024neural}.

However, constructing an articulable representation is challenging for four reasons. 
{First}, \emph{multi-part correspondence} across states is inherently ambiguous; individual parts may possess multiple articulation states, where inconsistent associations between states can lead to unstable motion learning.
{Second}, \emph{partial observability} is a significant issue, as surfaces occluded in one state may only be visible in another, requiring geometry to be jointly reconstructed across multiple states. 
{Third}, \emph{motion ambiguity} occurs when state supervision is sparse, allowing multiple joint configurations to fit the same observations and often resulting in implausible deformations. 
{Fourth}, \emph{model efficiency} is vital: naive 3D-GS introduces substantial parameter overhead and increases storage/transmission costs, thereby limiting real-time deployment.

Recent articulable Gaussian Splatting methods improves the motion modeling, but most still rely on dense 3D-GS \cite{xia2025drawer, articulatedgs,artgs,deformable}. In parallel, efficient triplane-based Gaussian Splatting representations, {e.g.}, TV-GS \cite{tvgs_icnc2026}, improve model compactness, yet they are not directly designed for articulation because their geometry are embedded in implicit triplane feature space. Therefore, existing approaches do not simultaneously satisfy accurate part-wise articulation and compact representation for model and transmission efficiency.

To fit this gap, we propose Multi-Part Triplane-based Gaussian Splatting (MP-TVGS), an end-to-end framework that combines a compact representation with explicit articulation modeling. Our method builds upon the triplane video-based dynamic Gaussian representation \cite{tvgs_icnc2026}, for its parameter efficiency and compression capability. For better articulation modeling, our key idea is to decouple canonical representation from motion: we first learn anchors and triplanes in a canonical space, and then apply part-wise forward kinematics to generate state-specific Gaussians. This design preserves feature consistency across different states while enabling controllable and accurate part motion.

Concretely, MP-TVGS introduces three key technical components: (1) a canonical multi-part triplane-based representation that jointly models geometry and appearance with reduced parameter cost; (2) a unified kinematic modeling that supports both revolute and prismatic joints with learnable part connectivity; and (3) regularization losses and warm-up training for joint types that encourage better joint position and geometric accuracy. Together, these components improve joint estimation robustness, articulation quality, and representation compactness.
In summary, our contributions are as follows:
\begin{itemize}
    \item We present an end-to-end multi-part framework built on triplane-based Gaussian Splatting for better parameter efficiency and articulated object modeling from multi-state multi-view images.
    \item We introduce a canonical representation with part-wise forward kinematics, enabling joint learning of structure, motion, and appearance.
    \item We propose new loss constraints to improve reconstruction in challenging regions while preserving part semantics and maintaining efficiency.
    \item We conduct experiments on multiple datasets and illustrate that the proposed method can achieve both model efficiency and high articulation accuracy.
\end{itemize}

\section{Related Work}

\subsection{Articulable Gaussian Splatting}
Building on 3D-GS~\cite{kerbl20233d}, recent studies extend Gaussian representations to articulated and deformable objects with controllable motion. Early efforts such as GART~\cite{gart} introduce an explicit Gaussian articulated template for capturing and rendering non-rigid articulated subjects from monocular videos. Template-free Articulated GS~\cite{templategs} further removes object-specific templates by automatically discovering skeletal structures from videos. PhysTwin~\cite{phystwin} moves toward physically grounded modeling by integrating spring--mass priors with generative shape representations for deformable object simulation.

Another line of work emphasizes implicit temporal deformation. 4D-Gaussians~\cite{4dgs} and Deformable-GS~\cite{deformable} encode motion dynamics into neural deformation modules to represent dynamic scenes. Category-specific methods have also been explored: MANUS~\cite{manus} focuses on markerless hand--object grasp capture with articulated Gaussians, while HHAvatar~\cite{hhavatar} targets high-fidelity head avatars with dynamic hair.

For complex multi-part objects, recent methods increasingly model part-level articulation explicitly. ArtGS~\cite{artgs} introduces a skinning-inspired design for part dynamics and improves articulation quality across diverse states. ArticulatedGS~\cite{articulatedgs} proposes a self-supervised optimization strategy that decouples strongly coupled variables, enabling stable reconstruction without 3D supervision or motion priors. REArtGS~\cite{reartgs} further strengthens reconstruction by adding geometric and motion constraints.

However, most articulable Gaussian Splatting models still rely on dense and explicit Gaussian parameterization. In contrast, our method adopts a triplane-based Gaussian Splatting to achieve more compact articulation object representation.

\subsection{Efficient Gaussian Splatting}
Recent work on efficient Gaussian Splatting focuses on reducing memory, storage, and rendering cost while preserving quality. A general idea is to reduce the number of Gaussian points. EAGLES~\cite{eagles} introduces dedicated pruning and quantized embeddings to reduce per-point redundancy. LightGaussian~\cite{lightgaussian} further refines pruning by removing globally insignificant Gaussians and combines spherical-harmonic distillation with Gaussian vector quantization for adaptive bitwidth reduction.

Efficiency is also improved through representation redesign. Memory-Efficient 4D GS~\cite{zhang2025mega} removes high dimensional spherical harmonics and decomposes color into a direct per-Gaussian term plus a lightweight shared predictor. DF-3DGS~\cite{dai2025efficient} addresses redundancy from a semantic perspective by decoupling color and semantic fields and introducing dynamic codebook quantization with autoencoder-based feature compression.

Beyond compression, several methods target faster reconstruction and rendering. MVSplat~\cite{chen2024mvsplat} directly predicts 3D-GS from sparse multi-view images, avoiding 3D-GS training steps. FlashGS~\cite{feng2025flashgs} provides system-level acceleration via optimized CUDA kernels, redundancy-aware Gaussian intersection tests, adaptive scheduling, and pipelined color computation.

Most relevant to our work, TV-GS~\cite{tvgs_icnc2026} introduces a Triplane video-based dynamic GS representation with anchors and MLP decoding. Sparse anchors query triplane features to generate dense neural Gaussians, and triplane features can be efficiently compressed with 2D video codecs. This direction highlights the promise of triplane-guided compact Gaussian modeling for dynamic scenes.

\begin{figure*}[h]
    \centering
    \includegraphics[width=0.9\linewidth]{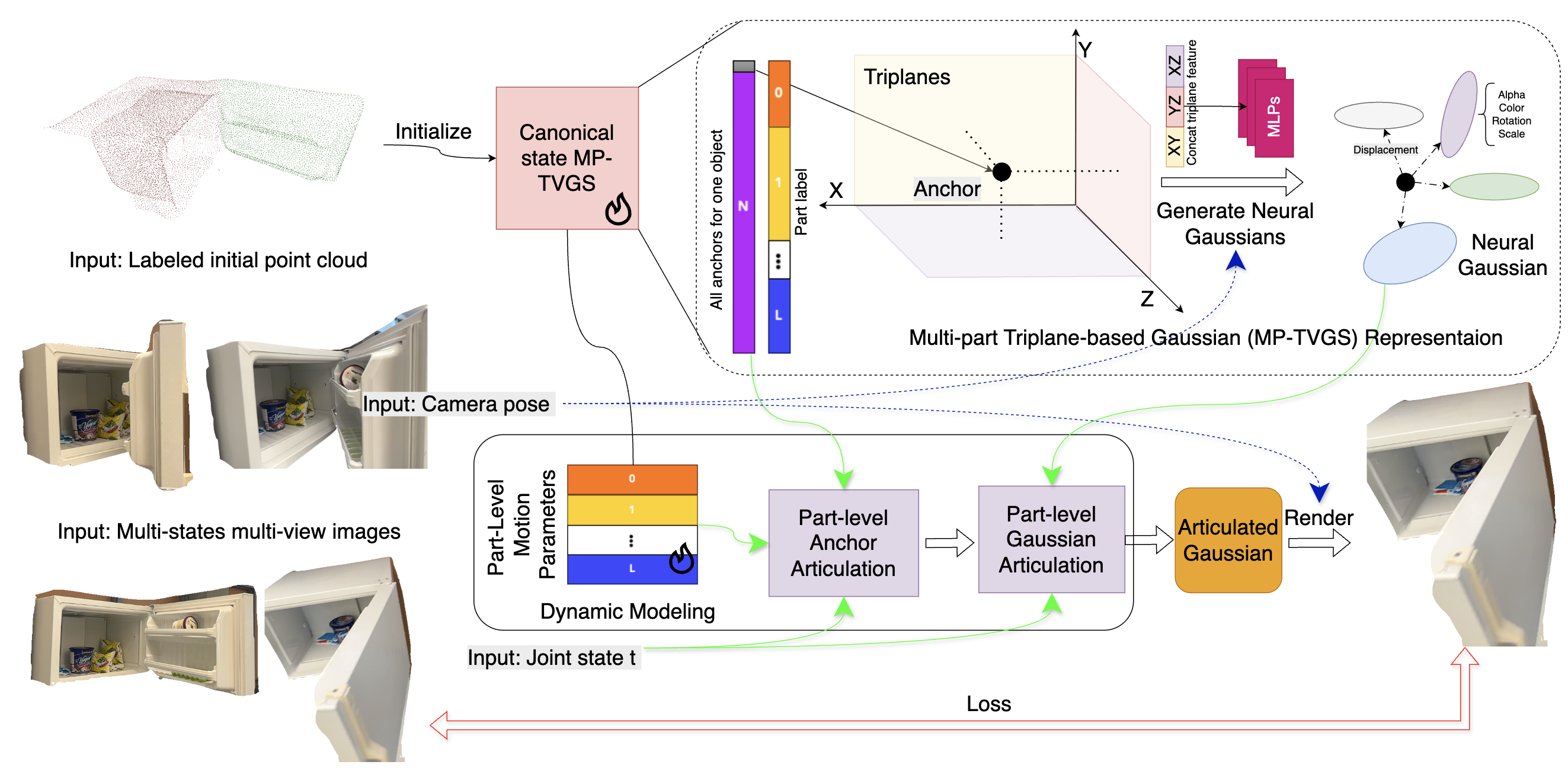}
    \caption{Overview of the proposed Multi-Part Triplane-based Gaussian Splatting (MP-TVGS) articulation pipeline: We learn the canonical state MP-TVGS along with part-level motion parameters. Articulation is achieved by applying SE(3) transformations to the MP-TVGS.}
    \label{fig:arch}
    \vspace{-2mm}
\end{figure*}

\section{Proposed Method}

\subsection{Overview}
Our goal is to build an articulable Gaussian Splatting representation that remains compact, controllable, and stable during optimization. Training from images of two observed articulation states ($t=0$ and $t=1$), we jointly learn geometry, appearance, and part-level kinematics. In inference, we can synthesize intermediate states for any $t\in[0,1]$.

Especially, given multi-view and multi-states RGB images and a part-labeled point cloud at the start state, MP-TVGS learns: (1) canonical anchors with part labels, (2) shared triplane features and lightweight MLP decoders, and (3) part-wise joint parameters with hierarchical connections. It decouples \emph{representation} from \emph{motion}: geometry and features are learned in a canonical space, while articulation is applied through explicit SE(3) transformations. 

\subsection{Multi-part Triplane-based Neural Gaussian Representation}
To improve representation efficiency, we introduce a part-level triplane-based Gaussian representation consisting of anchors, anchor labels, triplanes, and lightweight MLP decoders. The group of anchor points provides a coarse geometric representation for each part, while the triplanes and MLP decoders capture fine details and textures.

Given a set of 3D anchors $\{\mathbf{x}_v \in \mathbb{R}^3\}_{v=0}^{N_v-1}$ initialized from labeled point cloud $\mathbf{P}$, each anchor is assigned a part label $l_v \in \{0,1,\ldots,L-1\}$, where $L$ is the number of object parts. We normalize the anchor coordinates per channel across the anchor set as
\begin{equation}
\hat{\mathbf{x}}_v =
\frac{\mathbf{x}_v - \mathbf{x}_{\min}}
{\mathbf{x}_{\max} - \mathbf{x}_{\min}},
\end{equation}
where $\mathbf{x}_{\min}$ and $\mathbf{x}_{\max}$ are channel-wise min/max values over all anchors.

For each normalized anchor $\hat{\mathbf{x}}_v$, we project it onto three orthogonal planes (XY, YZ, XZ), bilinearly sample plane features, and concatenate them to obtain displacement and attribute features. Following TV-GS~\cite{tvgs_icnc2026}, we use two triplane groups: displacement triplanes $\mathbb{M}^d=\{\mathbb{M}_{XY}^d,\mathbb{M}_{YZ}^d,\mathbb{M}_{XZ}^d\}$ and attribute triplanes $\mathbb{M}^a=\{\mathbb{M}_{XY}^a,\mathbb{M}_{YZ}^a,\mathbb{M}_{XZ}^a\}$. Each plane has $N_f$ channels, resulting in $3 * N_f$ channels per triplane group.
Each triplane is defined at a fixed resolution (e.g., $128\times 128$) over normalized coordinates in $[0,1]$. To support multi-parts efficiently, we use a shared triplane representation for all parts rather than a separate triplane per part.

Given sampled displacement features $\mathbf{f}_v^d \in \mathbb{R}^{3 * N_f}$and attribute features $\mathbf{f}_v^a \in \mathbb{R}^{3 * N_f}$, MLPs decode them to neural Gaussian attributes. For each articulated and visible anchor, we spawn $N_k$ Gaussians, with attributes listed in Table~\ref{tab:gaussian-attrs}.
\begin{table}[t]
    \centering
    \caption{Each anchor generates $N_k$ Neural Gaussian attributes as follows.}
    \label{tab:gaussian-attrs}
    \begin{tabular}{ll}
        \hline
        \textbf{Type} & \textbf{Attributes} \\
        \hline
        View-independent & Positions $\left\{\mu_{v,k}\right\}_{k=0}^{N_k-1}$ \\
        \hline
        \multirow{4}{*}{View-dependent} & Color $\left\{c_{v,k}\right\}_{k=0}^{N_k-1}$ \\
        & Opacity $\left\{o_{v,k}\right\}_{k=0}^{N_k-1}$ \\
        & Rotation $\left\{q_{v,k}\right\}_{k=0}^{N_k-1}$ \\
        & Scale $\left\{s_{v,k}\right\}_{k=0}^{N_k-1}$ \\
        \hline
    \end{tabular}
    \vspace{-2mm}
\end{table}
Following TV-GS~\cite{tvgs_icnc2026}, view-dependent attributes additionally take viewing direction as input. Given camera position $\mathbf{x}_c=(x_c,y_c,z_c)$ and anchor position $\mathbf{x}_v$, the viewing direction is
\begin{equation}
\boldsymbol{\omega}_{vc}=\frac{\mathbf{x}_c-\mathbf{x}_v}{\left\|\mathbf{x}_c-\mathbf{x}_v\right\|_2}.
\end{equation}
Note that we only run the MLPs over a visible subset of anchors to reduce computation and MLPs are lightweight 2 layers structure following TV-GS \cite{tvgs_icnc2026}. 

\subsection{Dynamic Modeling}
Achieving dynamic motion in MP-TVGS remains a significant challenge. In the TV-GS pipeline \cite{tvgs_icnc2026}, Gaussian attributes are generated by querying features from normalized triplanes using anchor positions. Because each anchor position and its corresponding triplane features are tightly bound together after training, moving an anchor while the triplanes remain fixed causes it to query incorrect features, resulting in inaccurate Gaussian attribute generation.

To address this issue, we decouple the triplane representation from motion. Specifically, we define a learnable \textbf{canonical state} MP-TVGS, denoted as $\mathcal{G}^0$, together with part-wise motion parameters $\Psi = <\psi,\phi>$, where $\psi$ represents the joint parameters and $\phi$ represents the connection parameters. Any state-specific Gaussian $\mathcal{G}^t$ can be derived via a per-Gaussian global SE(3) transformation $\ddot{T}^{0\rightarrow t}$ parameterized by $\Psi$:
\begin{equation}
    \mathcal{G}^t = \ddot{T}^{0\rightarrow t}\mathcal{G}^0, \quad t \in [0,1]
\end{equation}
This design keeps anchors in the canonical space for consistent feature querying while enabling explicit part-level motion to generate the final articulated Gaussians.

\subsubsection{Joint Type Modeling}
To model part dynamics, we introduce two types of joints:

\noindent \textbf{Prismatic Joints:} These model linear displacement along a unit direction $\mathbf{d}$ with distance $s$. The $4 \times 4$ transformation matrix can be describe as:
    \begin{equation}
    T_{\mathrm{pris}}(\mathbf{d}, s) = \begin{bmatrix} I & s \cdot \mathbf{d} \\ \mathbf{0}^\top & 1 \end{bmatrix}
    \end{equation}
where $I$ is the $3 \times 3$ identity matrix.

\noindent \textbf{Revolute Joints:} These model rotation around a joint origin $\mathbf{m}$ and rotation axis $\mathbf{a}$ with a degree of $\theta$. We take advantage of axis-angle rotation and the transformation matrix can be described as:
    \begin{equation}
    T_{\mathrm{rot}}(\mathbf{m}, \mathbf{a}, \theta) = \begin{bmatrix} \mathbf{R}(\mathbf{a}, \theta) & \mathbf{m} - \mathbf{R}(\mathbf{a}, \theta)\mathbf{m} \\ \mathbf{0}^\top & 1 \end{bmatrix}
    \end{equation}
where $\mathbf{R}(\mathbf{a}, \theta)$ denotes the $3 \times 3$ rotation matrix.

By restricting articulation to these two joint types, we reduce the motion search space and improve optimization stability while maintaining a physically interpretable representation of articulated motion.

\subsubsection{Local Transformation Matrices}
After defining the two joint types, we parameterize the articulation of each part with a set of joint parameters. Specifically, the joint parameters for part $i$ are defined as
\begin{equation}
\psi_i = [\delta_i, \mathbf{m}_i, \mathbf{d}_i, \mathbf{a}_i, u_i, r_i] \in \mathbb{R}^{12},
\end{equation}
where $\delta_i \in \mathbb{R}$ is the joint-type logit, $\mathbf{m}_i \in \mathbb{R}^3$ denotes the joint center, $\mathbf{d}_i \in \mathbb{R}^3$ represents the translation direction of the prismatic joint, and $\mathbf{a}_i \in \mathbb{R}^3$ denotes the rotation axis of the revolute joint. The scalars $u_i \in \mathbb{R}$ and $r_i \in \mathbb{R}$ control the motion magnitude for the prismatic and revolute joints, respectively.

From these parameters, we compute the state-dependent motion values as:
\begin{itemize}
\item \textbf{Revolute angle:} $\theta_i(t) = \pi \cdot \tanh(r_i), t$;
\item \textbf{Prismatic displacement:} $s_i(t) = u_i, t$;
\item \textbf{Joint type weight:} $\alpha_i = \sigma(\delta_i) \in [0,1]$.
\end{itemize}

Then, the local transformation ${T}_i({t}_i,\psi_i)$ that combines the rotation and translation decoded from $\psi_i$ can be obtained via:
\begin{equation}
    \begin{aligned}
    {T}_i({t}_i,\psi_i) &= (1-\alpha_i)\cdot{T}_{\mathrm{pris},i}(\mathbf{d}_i,{s}_i({t}_i)) \\
    & + \alpha_i\cdot{T}_{\mathrm{rot},i}({{\mathbf{m}_i,\mathbf{a}}_i,\theta}_i({t}_i))
    \end{aligned}
    \label{eq:joint_trans}
\end{equation}

where ${t}_i$ is the joint state for part $i$.
\begin{figure}
    \centering
    \includegraphics[width=1\linewidth]{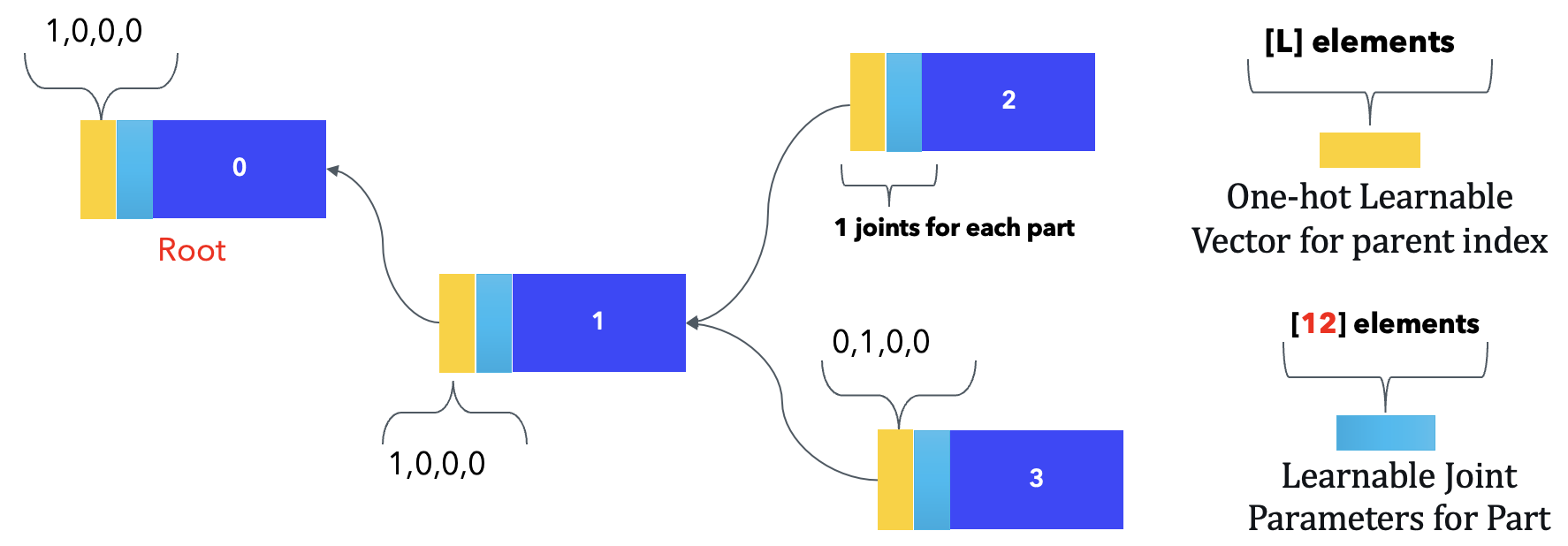}
    \caption{An illustration of part-level motion parameter. It includes connection parameters and joint parameters. We show an example with 4 parts.}
    \label{fig:connection}
\end{figure}

\subsubsection{Global Transformation Matrices with Forward Kinematic}
For articulated objects with multiple parts, the motion of each part depends on the motion of its parent. To model this dependency, we introduce a forward kinematics formulation for part-level articulation. As illustrated in Fig.~\ref{fig:connection}, each part $i$ is associated with two parameter sets: (1) a one-hot parent connection vector $\phi_i$ that defines its parent in the hierarchy, and (2) a joint parameter vector $\psi_i$ that specifies its local motion.

Based on the parent connection vectors, we first construct a hierarchical connectivity tree. Given the part state $t_i$, the joint parameters $\psi_i$, and the local part transformation $T_i(t_i,\psi_i)$, we compute the global transformations for all parts using forward kinematics. Note that if a part selects itself as the parent, it is treated as the root of the hierarchy. 

Specifically, we traverse the directed tree from the root to all nodes and recursively compute the global transformation $\ddot{T}i$ for each part:
\begin{equation} 
\ddot{T}_i = \begin{cases} \mathbf{I}, & \text{if root}, \\ \ddot{T}_{\tau_i} T_i, & \text{otherwise}. \end{cases} 
\end{equation}
where $\mathbf{I}$ is the $4\times4$ identity matrix for the root part, $T_i$ denotes the local SE(3) transformation of part $i$, and $\ddot{T}{\tau_i}$ is the global transformation of its parent $\tau_i$. 


\subsubsection{Anchors and Neural Gaussian Articulation}
Next, we articulate the canonical MP-TVGS $\mathcal{G}^0$ using the global transformation matrices. As mentioned earlier, some neural Gaussian properties are view-dependent and tied to the anchor positions. When a part undergoes translation or rotation, the corresponding view-dependent features must also be updated. To handle this, for view-dependent attributes, we articulate anchors and obtain the updated view directions, ensuring that the neural predictions remain consistent with the dynamic pose. Thus, we apply global transformation matrices for each part to both the anchors (for view-dependent features) and the generated neural Gaussians to obtain the state-specific Gaussian representation. For view-independent attributes, we directly use the static canonical anchors as input.

For the anchor articulation, we group and articulate anchors according to their part labels $l_v$, applying per-part transformations using the global matrices $\ddot{{T}}_i \in \mathrm{SE}(3)$.
Especially, for each group of anchors $\mathbf{X}_{i}$ in part $i$, we apply the global transform ${\ddot{T}}_i$:
\begin{equation}
\begin{bmatrix}
\hat{\mathbf{X}}_{i} \\
\mathbf{1}
\end{bmatrix}
=
\ddot{T}_i
\begin{bmatrix}
\mathbf{X}_{i} \\
\mathbf{1}
\end{bmatrix}
\label{eq:articulate}
\end{equation}
where $\mathbf{1}$ is a vector of ones appended to $\mathbf{X}_{i}$. This aligns each anchor to its articulated position in the world space.

Neural Gaussians are generated from the canonical anchors, with positions initially defined in the canonical space and must be transformed to reflect the current pose. Note that we need to identify the visible anchors following the TV-GS procedure \cite{tvgs_icnc2026}. Then, similar to anchors, we group and articulate Gaussian positions on a per-part basis. Since each anchor spawns $N_k$ Gaussians, we duplicate the part labels $N_k$ times to associate each Gaussian with its corresponding part. Using these labels, we group Gaussians by part and apply the per-part global transformations $\ddot{{T}}_i \in \mathrm{SE}(3)$, as in Eq.~\ref{eq:articulate}.

\subsection{Anchor Adjustment}
Another key component of TV-GS is anchor adjustment, which dynamically adds new anchors or removes unused ones. We extend this mechanism to MP-TVGS to maintain adaptive and efficient volumetric representations. Given the input anchors ${{\mathbf{x}_v}}$ and their corresponding labels ${{l_v}}$, the Anchor Growing function adds new anchor points based on the gradient information of neural Gaussians. The goal is to increase anchor density in high-gradient regions, improving spatial resolution and expressiveness. Conversely, Anchor Pruning removes anchors that are invisible or contribute minimally to scene rendering.

\begin{figure}[t]
\centering
\includegraphics[width=1\linewidth]{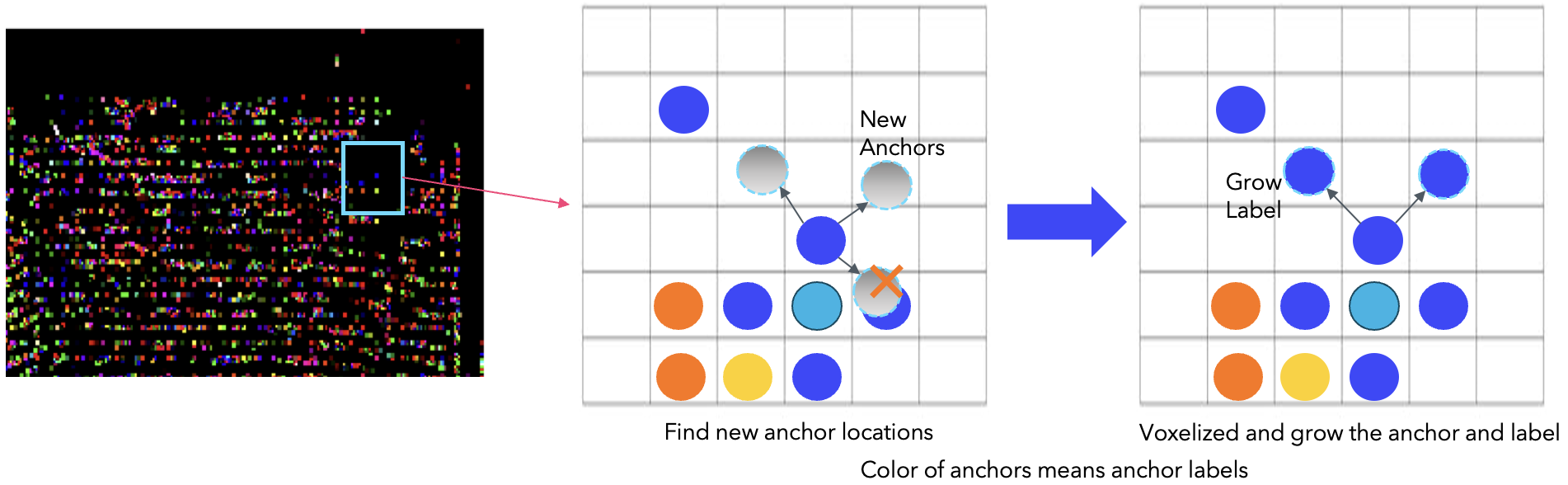}
\caption{Illustration of anchor growing with labels.}
\label{fig:anchor-grow}
\end{figure}

Specifically, during training, anchor growing is guided by gradients of neural Gaussian positions. Gradients are accumulated over 100 epochs and averaged per anchor. Anchors with average gradient magnitudes exceeding a threshold are identified as high-gradient anchors, indicating regions requiring finer spatial detail. Candidate positions for new anchors are derived from the associated neural Gaussian positions and each new anchor inherits the label of its originating anchor, ensuring semantic consistency while adaptively refining the volumetric representation, as illustrated in Fig.~\ref{fig:anchor-grow}.

Anchor pruning is applied after anchor growing. It leverages the opacity values of neural Gaussians: during each training epoch, opacity contributions from all offsets are accumulated per anchor. Anchors with near-zero accumulated opacity are considered negligible and removed. This selective pruning reduces computational redundancy, maintains a compact representation, and focuses modeling resources on regions of high significance.


\begin{table*}[h]
\centering
\caption{Comparison of axis estimation accuracy and novel view synthesis across different object categories on the PARIS-synthetic dataset. For the PSNR evaluation, we average the scores of start and end states.}
\resizebox{\textwidth}{!}{%
\begin{tabular}{llcccccccccc}
\toprule
Metric & Method & FoldChair & Fridge & Laptop & Oven & Scissor & Stapler& USB & Washer & Blade & Storage \\
\midrule
\multirow{6}{*}{Axis Angle} 
& Ditto~\cite{ditto}   & 89.35 & 89.30 & 3.12 &  0.96 & 4.50 & 89.86& 89.77 & 89.51& 79.54 &6.32  \\
& PARIS~\cite{liu2023paris}   & 15.79  & 2.93  & 0.03 & 7.43 & 16.62 & 8.17 & 0.71 & 18.40& 41.28 &0.03 \\
& DTA~\cite{weng2024neural}       & 0.03  & 0.09  & 0.07 & 0.22 & 0.10 & 0.07&  0.11 & 0.36 & 0.20 & 0.09 \\
& ArticulatedGS~\cite{articulatedgs}  & 0.02  & 0.04 & 0.07&  0.04 & 0.20 & 0.30 & 0.30 & 0.06 & 1.99 & 0.05 \\
& ArtGS~\cite{artgs}  & \textbf{0.01}  & 0.03  & {0.01} & \textbf{0.01} & 0.05 & \textbf{0.01} & \textbf{0.04} & {0.02} & \textbf{0.03}& \textbf{0.01} \\
& Ours                 & {0.03} & \textbf{0.04} & \textbf{0.00} & {0.04} & \textbf{0.02} & {0.07} & {0.07} & \textbf{0.02} & 0.14 & 0.02  \\
\midrule
\multirow{6}{*}{Axis Position}
& Ditto~\cite{ditto}   & 3.77  & 1.02  & 0.01& 0.13 & 5.70 & 0.20 & 5.41 & 0.66 & - & - \\
& PARIS~\cite{liu2023paris}   & 0.25 & 1.13 & 0.00 & 0.05 & 1.59 & 4.67 &3.35 &3.28 & - & -\\
& DTA~\cite{weng2024neural}       & 0.01 & 0.01 & 0.01 & 0.01 & 0.02& 0.02& 0.00 & 0.05 & - &- \\
& ArticulatedGS~\cite{articulatedgs}  & 0.00 & 0.00 & 0.00 & 0.01 & 0.00 & 0.00 &0.00 & 0.00 & - & - \\
& ArtGS~\cite{artgs}  & 0.00 & 0.00 & 0.01 & 0.00 & 0.00 & \textbf{0.01} & 0.00 & {0.00} & - & - \\
& Ours                 & \textbf{0.00} & \textbf{0.00} & \textbf{0.01} & \textbf{0.00} & \textbf{0.00} & {0.01} & \textbf{0.00} & \textbf{0.00} & - &- \\
\midrule
\multirow{4}{*}{PSNR}
& PARIS~\cite{liu2023paris}   & 31.50 & 37.67 & \textbf{37.26} & 35.30 & 38.37 & 38.49 & 39.07 & 40.08 & 38.29 & 36.18\\
& ArticulatedGS~\cite{articulatedgs}  & 42.26 & 37.26 & 36.23 & 36.66 & \textbf{41.06} & \textbf{43.10} & \textbf{41.68}  & {40.31} & 41.34 & 38.37\\
& ArtGS~\cite{artgs}  & 34.46 & 37.11& 34.09& 37.06& 38.29& 39.13& 39.64 & 38.50& 41.16& 37.24  \\
& Ours          & \textbf{44.07} & \textbf{38.59} & 37.04 & \textbf{37.81} & {40.60}& {42.46}& {40.36} &  \textbf{40.31}& \textbf{44.79} & \textbf{39.89}  \\
\bottomrule
\end{tabular}
}
\label{tab:axis_results}
\vspace{-2mm}
\end{table*}

\subsection{Training Objective}
The training objective combines photometric rendering supervision with joint and shape regularization. We render the articulated scene for a given camera pose and state and calculate its loss to the ground-truth view:
\begin{equation}
    \mathcal{L}=\mathcal{L}_{render}+\mathcal{L}_{reg}.
\end{equation}
Here, $\mathcal{L}_{render}$ measures fidelity between rendered and ground-truth views and is computed using L1 and SSIM loss: $\mathcal{L}_{render}=\lambda_{L1} \mathcal{L}_{L1}+(1-\lambda_{L1})\mathcal{L}_{SSIM}$. The regularization term $\mathcal{L}_{reg}$ encourages that the learned articulations are geometrically consistent and semantically interpretable.
\begin{equation}
\mathcal{L}_{\mathrm{reg}}=\lambda_{\mathrm{joint}}\mathcal{L}_{\mathrm{joint}} +\lambda_{\mathrm{sharp}}\mathcal{L}_{\mathrm{sharp}}+\lambda_{\mathrm{CD}}{\mathcal{L}}_{\mathrm{CD}}
\end{equation}

Each component in the regularization term is defined as:

\textbf{Joint-to-part distance loss.} We enforce that each predicted joint lies close to its associated part to preserve the physical meaning of joint locations:
\begin{equation}
    \begin{matrix}
    &\mathcal{L}_{\mathrm{joint}}=\frac{1}{L}\sum_{i=0}^{L-1}{\min_{\mathbf{x}\in\mathbf{X}_{i}}||\mathbf{m}_i-\mathbf{x}||_2^2}\\
    \end{matrix}
\end{equation}
where $\mathbf{m}_i\in\mathbb{R}^3$ is the predicted joint location and $\mathbf{X}_{i}$ are canonical anchors for part $i$.

\textbf{Joint-type sharpness loss.} Each joint predicts a sigmoid score $\alpha_i\in[0,1]$ for prismatic vs. revolute. We regularize its sharpness via:
\begin{equation}
    \begin{matrix}&\mathcal{L}_{\mathrm{sharp}}=\frac{1}{L}\sum_{i=0}^{L-1}{\alpha_i(1-\alpha_i)}\\
    \end{matrix}
\end{equation}
This encourages confident binary decisions.

\textbf{Gaussian shape loss.} During training, we also enforce that derived Gaussian positions ${\mu}_v\in\mathbb{R}^{N\ast N_k\times3}$ align with the start/end state point cloud $\mathbf{P}$ at the part level. For each part $i$, we compute a Chamfer Distance (CD) between ${\mu}_v^i$ and part level point cloud $\mathbf{P}_{i}$:
\begin{equation}
    \mathcal{L}_{\mathrm{CD}}=\frac{1}{L}\sum_{i=0}^{L-1}{\mathrm{CD}({\mu}_{v}^{i}\ ,\mathbf{P}_{i})}
\end{equation}

\textbf{Warm-up training schedule.} Early in training, we use soft interpolation between revolute and prismatic joints (Eq. \ref{eq:joint_trans}) to stabilize the joint type optimization. After 5000 iterations, we quantize the joint type and focus on learning the rest joint parameters. This is achieved via the Straight-Through Estimator (STE) \cite{huh2023straightening}:
\begin{equation}
\hat{\alpha}_i = \mathbb{1}[\alpha_i > 0.5] + \alpha_i - \alpha_i^{\mathrm{detach}},
\end{equation}
where $\mathbb{1}[\cdot]$ denotes the indicator function. During backpropagation, the gradient is approximated using a straight-through estimator while $\alpha_i^{\mathrm{detach}}$ prevents gradient flow through the binarization step.

\section{Experiment}
\begin{table*}[h]
\centering
\caption{Comparison of axis estimation accuracy across different object categories on the ArtGS-Multi dataset.}
\begin{tabular}{llcccccc}
\toprule
Metric & Method & Table-25493 & Table-31249  & Storage-45503  & Storage-47648  & Oven-101908  \\
 &  & (4 parts) &  (5 parts) & (4 parts) & (7 parts) & (4 parts) \\
\midrule
\multirow{3}{*}{Axis Angle} 
& DTA~\cite{weng2024neural}       & 24.35  & 20.62  & 51.18 & 19.07 & 17.83  \\
& ArtGS~\cite{artgs}  & 1.16  & 0.04  & 0.02 & \textbf{0.14} & 0.04 \\
& Ours                 & \textbf{0.07} & \textbf{0.03} & \textbf{0.01} & {0.21} & \textbf{0.04}  \\
\midrule
\multirow{3}{*}{Axis Position}
& DTA~\cite{weng2024neural}       & - & 4.2 & 2.44 & 0.31 & 6.51  \\
& ArtGS~\cite{artgs}  & - & 0.00 & 0.00 & 0.02 & 0.01  \\
& Ours                 & - & \textbf{0.01} & \textbf{0.00} & \textbf{0.00} & \textbf{0.00}  \\
\bottomrule
\end{tabular}
\label{tab:artgs_results}
\vspace{-2mm}
\end{table*}

\subsection{Experimental Setup}
\textbf{Datasets:}
We evaluate MP-TVGS on two widely used articulated-object benchmarks: PARIS \cite{liu2023paris} and ArtGS-Multi \cite{artgs}. PARIS contains 10 synthetic objects from the SAPIEN dataset~\cite{xiang2020sapien} and 2 real-world objects. Each object in PARIS has a simple two-part structure, with one static part and one movable part. In contrast, ArtGS-Multi is a more challenging benchmark, featuring objects with 3–6 movable parts connected via mixed revolute and prismatic joints. Both datasets provide 100 multi-view images per object state for training, while only PARIS provides novel-view images for testing.

\noindent\textbf{Implementation Details:}
We set the triplane feature dimension to $N_f=8$ (8 channels per plane for XY/YZ/XZ) and the triplane resolution to $128 * 128$. Each anchor spawns $N_k=10$ neural Gaussians. The training runs for 25,000 iterations. Since anchors are initialized from a labeled point cloud, anchor coordinates are kept fixed during the optimization \cite{tvgs_icnc2026}. For learnable MLPs and appearance-related parameters, we randomly initialize them and use a decayed learning-rate schedule (from $10^{-2}$ to $10^{-4}$ with delay multiplier 0.01), while the joint parameters are initialized with zeros and optimized with a different learning rate schedule (from $10^{-2}$ to $10^{-5}$ with delay multiplier 0.01) to stabilize the learning process.
The loss hypherparameter is set to $\lambda_{L1}=0.8 , \lambda_{\mathrm{joint}}=0.1, \lambda_{\mathrm{sharp}}=0.01$, and ${\ \lambda}_{\mathrm{CD}}=0.25$.

\noindent\textbf{Start/End State Point Cloud Labeling:}
To generate labeled point clouds from multi-view images, we leverage the VGGT model~\cite{wang2025vggt} to reconstruct both start and end state point clouds from multi-view, multi-state images. Here, we assume that the number of articulated parts is known. Following~\cite{artgs}, we apply Hungarian matching to identify the base part shared between the two point sets based on point-wise distance. The remaining points are then treated as moving parts, for which we apply the K-means clustering algorithm to identify multiple articulated components.

\noindent\textbf{Evaluation Metrics:}
Following previous methods~\cite{liu2023paris, artgs, articulatedgs}, we evaluate articulation accuracy using two standard metrics: \emph{axis-angle error} and \emph{axis-position error} (revolute joints only). The axis-angle error measures the angular deviation between the predicted and ground-truth joint directions, while the axis-position error measures the shortest distance between the predicted and ground-truth 3D joint axes. For both metrics, lower values indicate better articulation estimation. We also report the Novel View Synthesis quality using the Peak Signal-to-Noise Ratio (PSNR). In addition, we report the trained model size (in MB) to reflect the efficiency of the representation.

\noindent\textbf{Compared Methods:}
We compare with previous state-of-the-art (SOTA) articulated Gaussian baselines, including Ditto\cite{ditto}, Paris\cite{liu2023paris}, ArticulatedGS \cite{articulatedgs}, ArtGS\cite{artgs}, and DTA \cite{weng2024neural}. For a fair comparison, we use the same train/test split and report per-object results.

\subsection{Quantitative Results}

We first evaluate the accuracy of the joint parameters and the rendering quality using PARIS-synthetic dataset. In Table~\ref{tab:axis_results}, MP-TVGS outperforms most methods and achieves competitive performance in terms of axis-angle and axis-position errors. In addition, for the novel view rendering quality, MP-TVGS achieves a high PSNR value and outperforms previous methods in most samples.

\begin{figure}
    \centering
    \includegraphics[width=1\linewidth]{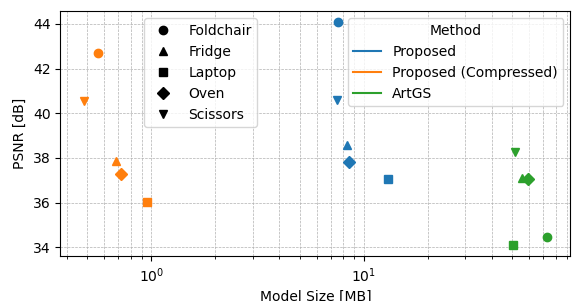}
    \vspace{-6mm}
    \caption{The model size and performance of different methods. We apply TV-GS compression with a QP=10.}
    \label{fig:qp_exp}
    \vspace{-4mm}
\end{figure}

We also demonstrate the efficiency of MP-TVGS, achieving a significantly smaller model size while maintaining competitive performance. Figure~\ref{fig:qp_exp} illustrates the results. Our method provides a more efficient representation, reducing the model size by nearly $3$ times compared to the previous state-of-the-art ArtGS. Following~\cite{tvgs_icnc2026}, we further compress the trained MP-TVGS using an MPEG codec with a quantization parameter (QP) of $10$. Notably, the resulting model size is reduced to less than 1 MB while maintaining comparable performance.

Since PARIS contains only simple objects with two articulated parts, we further evaluate our method on the ArtGS-Multi dataset. The results are presented in Table~\ref{tab:artgs_results}. We observe that MP-TVGS achieves better performance as the number of articulated parts increases compared to other methods, indicating that our part modeling generalizes well beyond simple two-part motions.


\begin{table}[t]
    \centering
    \caption{Quantitative results on the PARIS-real dataset.}
    \vspace{-2mm}
\begin{tabular}{llcc}
\toprule
Metric & Method & Fridge & Storage  \\
\midrule
\multirow{6}{*}{Axis Angle} 
& Ditto~\cite{ditto}   & \textbf{1.71} & 5.88 \\
& PARIS~\cite{liu2023paris}   & 1.90  & 30.10 \\
& DTA~\cite{weng2024neural}       & 2.08 & 13.64   \\
& ArticulatedGS~\cite{articulatedgs}  & 5.41  & 41.52 \\
& ArtGS~\cite{artgs}  & 2.09  & \textbf{3.47}  \\
& Ours                 & {1.85} & {10.48}  \\
\midrule
\multirow{6}{*}{Axis Position}
& Ditto~\cite{ditto}   & 1.84  & -  \\
& PARIS~\cite{liu2023paris}   & 0.50 &  -\\
& DTA~\cite{weng2024neural}       & 0.59 &- \\
& ArticulatedGS~\cite{articulatedgs}  & \textbf{0.06}  & - \\
& ArtGS~\cite{artgs}  & {0.47}  & - \\
& Ours                 & {0.54} & - \\
\bottomrule
\end{tabular}
    \label{tab:real}
    \vspace{-0mm}
\end{table}

To further assess the robustness of our algorithm on real samples, we evaluate MP-TVGS on two real-world samples from the PARIS dataset. Table~\ref{tab:real} presents the {results on real objects}. Our method generalizes well to real-world data and still achieves competitive performance.

\subsection{Qualitative Results}
\begin{figure*}[h]
    \centering
    \vspace{-0mm}
    \includegraphics[width=0.95\linewidth]{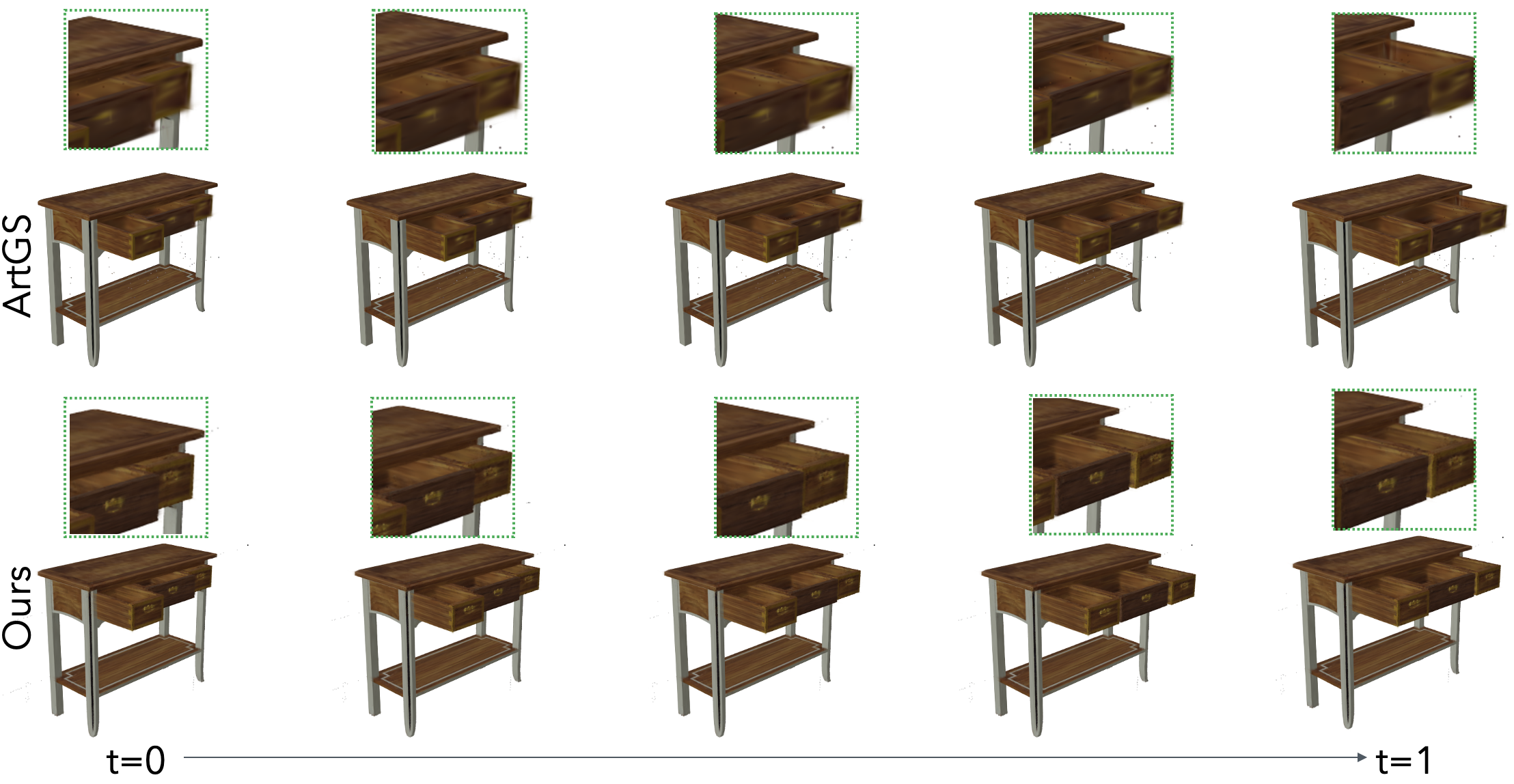}
    \caption{Illustration of unseen states inference compared to previous SOTA ArtGS. Our method reconstructs shape with rich details.}
    \label{fig:visual}
    \vspace{-0mm}
\end{figure*}

We compared the performance of articulation of unseen states by setting different states ranging from [0,1]. Since there has no ground truth for these states, we illustrate the visual results compared to previous SOTA ArtGS in Fig. \ref{fig:visual}. The rendered results demonstrate coherent part motion and stable appearance under interpolation between start and end states. After zooming in, we see that MP-TVGS preserves clear part boundaries and avoids severe blurry artifacts.

\subsection{Ablation Study}
We conduct ablation studies to evaluate the importance of different constraints and warm-up training strategy. The results are presented in Table \ref{tab:abl}.

\textbf{Warm-up schedule:}
We observed a Fail for learning accurate joint types after removing the warm-up steps.
Since the STE outputs either a prismatic or revolute type and optimizes only the corresponding parameters, the transition between the two joint types becomes discontinuous, making it difficult for the model to switch and optimize toward the opposite joint type during training.

\textbf{Gaussian shape loss:}
Furthermore, the Gaussian shape loss plays an important role in learning accurate joint parameters across the two states. It encourages the generated Gaussian positions to follow the geometry of the start/end state point clouds, leading to better articulation estimation.

\textbf{Joint-to-part distance loss:}
Finally, the joint-to-part distance constraint also slightly improves the performance. It helps constraint the spatial relationship between the location joints and their corresponding parts and makes the training more stable and physically reasonable.

\begin{table}[ht]
\centering
\caption{Ablation study comparing the performance of different model components on the ArtGS-Multi dataset.}
\begin{tabular}{lcc}
\toprule
\multirow{2}{*}{Ablation} & \multicolumn{2}{c}{Storage 47648 (7 parts)} \\
\cmidrule(lr){2-3}
 & Axis Angle & Axis Position \\
\midrule
\textcolor{black}{W/O Warm-up} & Fail & Fail \\
\textcolor{black}{W/O Shape Loss} & 30.51 & 1.57 \\
\textcolor{black}{W/O Joint-Part Distance} & {0.23} & 0.93 \\
Full & \textbf{0.21} & \textbf{0.00} \\
\bottomrule
\end{tabular}
\vspace{-4mm}
\label{tab:abl}
\end{table}

\section{Conclusion}
In this work, we present MP-TVGS, an efficient multi-part triplane-based Gaussian Splatting representation for articulable object modeling. By incorporating a canonical triplane-based Gaussian representation as the structural backbone, our approach bridges different articulation states and provides a consistent reference space for joint learning and parameter optimization. It enables accurate part motion modeling, which supports both prismatic and revolute connections, and achieves photorealistic rendering across articulated states, allowing the simultaneous learning of joint types, parameters, and Gaussian Splatting attributes in an end-to-end framework.
Extensive experiments on multiple datasets demonstrate that MP-TVGS achieving competitive results compared to existing SOTA methods in both per-part joint parameter estimation and object reconstruction quality while maintaining high model efficiency.

{
    \small
    \bibliographystyle{ieeenat_fullname}
    \bibliography{main}
}


\end{document}